\documentclass[10pt,twocolumn,letterpaper]{article}

\usepackage[pagenumbers]{cvpr} %

\usepackage{float}
\usepackage{makecell}

\usepackage[most]{tcolorbox}
\usepackage{listings}
\usepackage{caption}

\usepackage{array}
\usepackage{booktabs}
\usepackage{tabularx}
\usepackage{capt-of}

\definecolor{cvprblue}{rgb}{0.21,0.49,0.74}
\usepackage[pagebackref,breaklinks,colorlinks,allcolors=cvprblue]{hyperref}

\usepackage{algorithm,algpseudocode}
\usepackage{algorithmicx}

\usepackage{graphicx}
\usepackage{amssymb}
\usepackage{booktabs}

\usepackage[utf8]{inputenc} %
\usepackage[T1]{fontenc}    %
\usepackage{url}            %
\usepackage{booktabs}       %
\usepackage{amsfonts}       %
\usepackage{nicefrac}       %
\usepackage{microtype}      %
\usepackage{xcolor}         %
\usepackage{amsthm}

\usepackage{color}
\usepackage{amsmath}
\usepackage{amssymb}
\usepackage{mathtools}
\usepackage{arydshln}
\usepackage{amsthm}
\usepackage{bm}
\usepackage{enumitem}
\usepackage{multirow}
\usepackage{cuted}

\usepackage{tikz}

\title{Hierarchical Visual Evidence Search for Training-Free High-Resolution Image Understanding}

\author{
	Hyojin Kwon$^{*}$ \hspace{10mm} 
	Hyunsoo Lee$^{*}$ \hspace{10mm} 
    Jonghyun Choi$^{\dagger}$ \\ 
	Seoul National University \\
	{\tt\small \{hj.kwon0326,\,philip21,jonghyunchoi\}@snu.ac.kr}
}

\newcommand{\methodname}{{HiVES}\xspace}

\begin{document}
\maketitle
\def\thefootnote{*}\footnotetext{Equal contribution.}
\def\thefootnote{$\dagger$}\footnotetext{Corresponding author. JC is with ECE, IPAI, ASRI in SNU}


\providecommand{\Norm}{\mathcal N}
\providecommand{\Proc}{\mathcal P}
\providecommand{\BBox}{\operatorname{BBox}}
\providecommand{\Ctx}{\operatorname{Context}}

\begin{abstract}
Pretrained large vision-language models (LVLMs) can overlook fine-grained evidence in high-resolution images.
Selective zooming can reveal such evidence, but identifying informative regions and preserving the context required for answering remain challenging. 
We propose \methodname{}, a training-free Hierarchical Visual Evidence Search framework that uses a pretrained LVLM’s internal representations without relying on external visual experts. 
Exploiting causal attention, we extract reference and referent attention in a single forward pass. 
Their attention masses guide head selection, while their spatial distributions are combined within selected heads and aggregated into guidance maps for recursive search.
We then jointly select candidate crops across depths to form a single evidence crop, balancing local detail with essential context. 
An efficient variant reuses observations from the original input image to estimate child attention and confidence scores, without requiring child-crop forward passes during recursive search. 
Experiments on V* Bench and HR-Bench with three distinct LVLM backbones show that \methodname{} generally outperforms training-free high-resolution image understanding baselines. 
On V* Bench, LLaVA-OneVision-2-8B-Instruct enhanced with \methodname{} also outperforms GPT-6 Astra and Claude Fable 5.1. 
Project website: \url{https://hyojin-0326.github.io/HiVES_website/}
\end{abstract}

\section{Introduction}
\label{sec:intro}

Large vision-language models (LVLMs)~\cite{wang2025internvl3, liu2023visual, an2026llava, li2024llava, Qwen2.5-VL, wang2024qwen2, team2026qwen3} connect visual encoders with large language models, enabling users to interact with visual content through natural language.
Beyond understanding, they can follow visual instructions, answer questions about objects and their attributes, and reason about relationships within a scene~\cite{hudson2019gqa, krishna2017visual}.
These capabilities support applications ranging from interactive visual assistance~\cite{gurari2018vizwiz, liu2023visual} to document understanding~\cite{mathew2021docvqa, kim2022ocr} and chart interpretation~\cite{masry2022chartqa, liu2025perception}.

These tasks become particularly challenging in ultra-high-resolution images, where the answer may depend on a small object, a subtle attribute, or a relationship between spatially separated objects~\cite{wu2024v, wang2025divide, wang2026traceable, zhang2025mme}.
Understanding the overall scene is insufficient when the decisive evidence occupies only a small portion of the image.
Although recent LVLMs support increasingly large images, limited visual token budgets can still obscure fine-grained details, while cluttered scenes make question-relevant evidence difficult to locate.
One line of research addresses these challenges through high-resolution visual encoding and additional training~\cite{li2024monkey, guo2024llava, huang2025hires, shi2026catching}, often involving specialized architectures, training data, and computational resources.
Alternatively, training-free visual search methods selectively explore and zoom into relevant regions of the original image, enabling pretrained LVLMs to access fine-grained visual evidence without modifying model parameters~\cite{li2025dyfo, shen2025zoomeye}.
This raises a key question: \emph{How can a pretrained LVLM use its existing knowledge to inspect the visual clue needed to answer a question in an ultra-high-resolution image?}

We propose \textbf{\methodname{}}, a \textbf{Hierarchical Visual Evidence Search} framework that uses a pretrained LVLM's internal representations to inspect question-relevant visual evidence.
Effective visual exploration requires both generating informative candidate views and selecting which views to use together for answering.
To generate candidate views, we first identify the visual elements relevant to the question and recursively explore zoomed-in views through a hierarchical search tree, where each child is a crop of its parent.
We guide child crop generation by combining element-conditioned cross-attention with a reference attention map that captures how the model attends to the image before seeing the question.
Both signals guide attention-head selection, while their relative spatial strengths determine which locations to emphasize within each selected head.
The resulting guidance proposes zoomed-in crops without external visual experts such as detectors or segmenters.
We assess whether each crop contains the intended elements and provides sufficient information to answer the question, using both assessments to guide further exploration.

Selecting the final visual input for answering requires considering how candidate views contribute to answering together.
Independently choosing the highest-confidence view for each element can produce redundant evidence or an unnecessarily large enclosing region.
We therefore retain candidates from different depths of the search tree and select a combination using our proposed objective.
The objective balances retention scores, attention overlap, and enclosing area, allowing a wider view of one element to be selected alongside a closer view of another.
We then extract the region enclosing the selected views as a single visual input to predict the answer. %

To reduce computation during search, we additionally introduce an efficient variant that reuses the internal representations computed for the original high-resolution image, avoiding additional LVLM forward passes on candidate crops.
This variant offers a promising performance--computation trade-off while retaining recursive exploration and candidate selection.
We evaluate our framework across multiple LVLM backbones, including LLaVA-1.5-7B~\cite{liu2024improved}, InternVL3.5-8B~\cite{wang2025internvl3}, and LLaVA-OneVision-2-8B-Instruct~\cite{an2026llava}, on V* Bench~\cite{wu2024v} and HR-Bench~\cite{wang2025divide}, demonstrating state-of-the-art performance across training-free baselines.
The efficient variant effectively reduces cumulative visual token usage while still maintaining comparable performance against baselines.
We summarize our contributions:
\begin{itemize}
    \item We propose an attention-guided child crop generation mechanism that combines element-conditioned attention with a reference obtained before the question is read to emphasize relevant locations for zooming in.
    \item We formulate cross-depth joint crop selection to choose candidate crops for various elements together, by balancing retention scores, attention overlap, and enclosing area.
    \item We introduce an efficient variant that reuses the original high-resolution image's internal representations to explore candidate crops without additional LVLM forward passes on those crops during search.
    \item Experiments on V* Bench and HR-Bench demonstrate state-of-the-art performance across multiple LVLM backbones without additional training.
\end{itemize}

\section{Related work}
\label{sec:rel_work}

\paragraph{Large Vision-Language Models (LVLMs).}
LVLMs combine vision and language to understand images and answer questions.
Recent advances span visual encoding, multimodal training, and reasoning.
LLaVA-1.5~\cite{liu2024improved} establishes a simple encoder--language model design by connecting CLIP~\cite{clip} to Vicuna through a multilayer network and applying visual instruction tuning.
Within this design, Gemma 3~\cite{team2025gemma} integrates a SigLIP~\cite{zhai2023sigmoid} vision encoder, while LLaVA-OneVision-2~\cite{an2026llava} combines its OneVision encoder~\cite{li2024llavaonevision} with compressed-video information for spatiotemporal understanding.
Beyond visual encoding, Qwen3.5~\cite{team2026qwen3} jointly trains on text, images, and video using a hybrid recurrent--attention architecture.
Alongside these architectural developments, InternVL3.5~\cite{wang2025internvl3} combines offline and online reinforcement learning for reasoning, with adaptive visual resolution and separate vision--language deployment for efficiency.
Despite these advances, high-resolution visual question answering remains challenging when answers depend on small objects or fine details.
Our method enables high-resolution visual question answering by using the model's internal representations to guide cropping and select the view used for answering.

\paragraph{High-resolution visual question answering.}
Resizing high-resolution images to a fixed input resolution can obscure fine details needed for question answering~\cite{liu2024improved}.
To preserve these details, existing work processes images at higher resolutions by encoding image tiles separately~\cite{li2024llavaonevision} or using vision encoders that accept variable-sized inputs~\cite{wang2024qwen2,agrawal2024pixtral}.
However, full-image processing can be costly, and visual distractors hinder evidence recognition~\cite{zhang2024exploring}.
To address this, prior works search for relevant crops and encode the selected regions.
Some methods~\cite{wu2024v,wang2025retrieval,yang2026mrd} use external visual expert models in addition to the LVLM to locate relevant regions, introducing external module dependencies.
Others methods use the pretrained LVLM's own predictions, attention, or gradients.
HAVC~\cite{xie2026head} identifies heads that attend to the correct text regions in an OCR task. 
For cropping, it then selects and weights their attention maps according to how tightly the attention is concentrated in the image and how much increasing that attention would raise the predicted token's probability. 
Relative attention proposed in ViCrop~\cite{khayatkhoei2025mllms} averages attention across heads at the starting answer position and maps it to image space. It then divides this map element-wise by the corresponding map obtained with the generic instruction ``Write a general description of the image.''
This requires two LVLM forward passes to compute the relative attention map: one with the original query, and another with the generic instruction. 
Our work also corrects each head's attention map using attention from the token immediately following the image tokens.
We then combine the maps to guide cropping, all within a single forward pass by leveraging the causal attention structure.

\begin{figure*}[t]
    \centering
    \includegraphics[width=\linewidth]{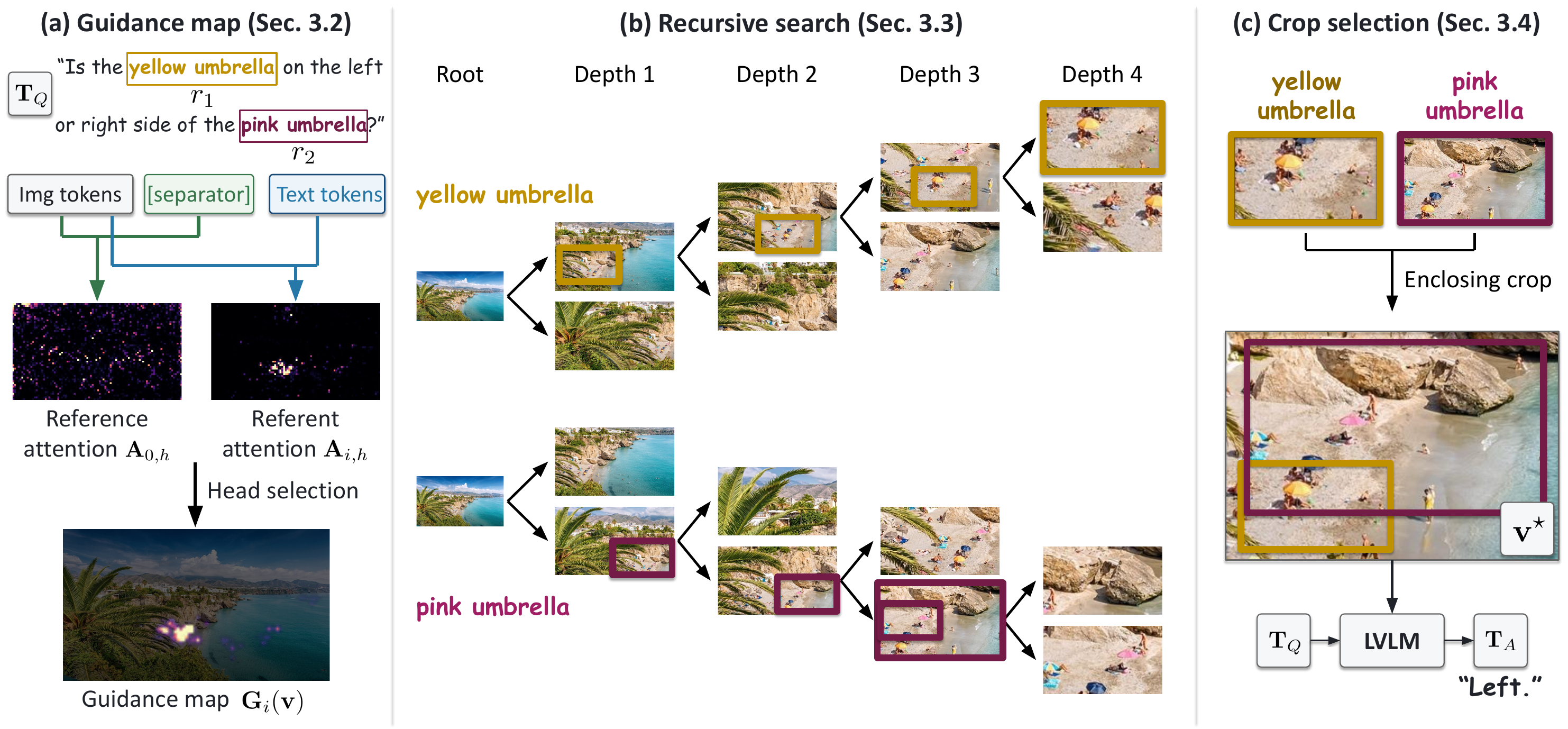}
    \caption{Overview of our method, \methodname{}. (a) We obtain question-independent reference attention and referent-conditioned attention within a single forward pass, then use them for head selection and spatial gating to construct a guidance map.
    (b) For each referent, guidance maps propose child crops, while presence and answerability scores guide recursive exploration through the search tree.
    (c) We jointly select candidate crops across search depths and extract their enclosing image region as a single evidence crop $\mathbf v^\star$.
    The pretrained LVLM receives this evidence crop and the question to predict the final answer.}
    \vspace{-2mm}
    \label{fig:method}
\end{figure*}

\section{Method}
\label{sec:method}

\subsection{Overview}
\label{sec:overview}

Given a high-resolution image $\mathbf I$ with spatial dimensions $H\times W$ and a question $\mathbf T_Q$, \methodname{} identifies an \emph{evidence crop} $\mathbf v^\star$ for predicting the answer $\mathbf T_A$.
We first use the frozen LVLM in text-only mode to extract referents $\{r_i\}_{i=1}^{n_r}$ from the question.
For example, \emph{Is the man standing to the left of the red car?} yields \emph{the man} and \emph{the red car}.
For each referent $r_i$, we perform a recursive tree-structured search rooted at $\mathbf I$, where a node represents a crop $\mathbf v$ and an edge connects it to a zoomed-in child.

Attention guides child generation (Sec.~\ref{sec:method_guidance}), while presence and answerability guide further exploration (Sec.~\ref{sec:method_confidence}).
We jointly select candidate crops from different depths and enclose them in $\mathbf v^\star$ for final QA (Sec.~\ref{sec:method_union}).
An efficient variant estimates child observations from $\mathbf I$ to eliminate child-crop forward passes during search (Sec.~\ref{sec:efficient_forward}).
We define the image domain as $\Omega(I) = [0, W] \times [0, H]$.
For each crop $v$, $\Omega(v) \subseteq \Omega(I)$ denotes the region
it covers in the original image coordinates.
This section presents the main steps of \methodname{}, with full technical details provided in the appendix.

\subsection{Attention-guided child crop generation}
\label{sec:method_guidance}

For a referent $r_i$ and a current crop $\mathbf v$, we construct a \emph{guidance map} $\mathbf G_i(\mathbf v)$ to identify regions for further zooming.
At the root, $\mathbf v=\mathbf I$.
Attention heads differ in their ability to localize visual referents, so aggregating every head can obscure useful evidence~\cite{kang2025your}.
We instead select heads using question-independent image attention and gate their spatial responses before aggregation.

\paragraph{Attention head selection.}
We distinguish how much a head attends to the image from where that attention is distributed.
For head $h$, the \emph{attention mass} $m_{i,h}(\mathbf v)$ measures its attention to image content, averaged over referent tokens and normalized across heads.
We smooth the spatial attention and suppress weak responses to obtain the normalized map $\mathbf A_{i,h}(\mathbf v)$, which describes where that attention is distributed.
We find that selecting heads solely by referent attention ignores how they attend to the image before encountering the question.
Our ablation shows that incorporating question-independent image attention improves accuracy (Sec.~\ref{sec:ablation_study}).
Hence we obtain \emph{reference attention} from the separator token between the visual and text tokens.
Since the separator token precedes the question, causal attention prevents it from accessing question tokens.
Using subscript $0$ for reference attention, we combine the two attention masses as:
\begin{equation}
    s_{i,h}(\mathbf v)
    =m_{i,h}(\mathbf v)^{1-\alpha}m_{0,h}(\mathbf v)^\alpha,
    \label{eq:head_score}
\end{equation}
where $\alpha$ controls the contribution of reference attention.
We select the top-$K$ heads and normalize their scores:
\begin{align}
    \mathcal H_i(\mathbf v)
    &=\operatorname{TopK}_h\!\left(s_{i,h}(\mathbf v)\right),\\
    w_{i,h}(\mathbf v)
    &=\frac{s_{i,h}(\mathbf v)}
    {\sum_{h'\in\mathcal H_i(\mathbf v)}s_{i,h'}(\mathbf v)}.
\label{eq:head_selection}
\end{align}

\paragraph{Guidance map calculation.}
Within each selected head, we compare referent attention with reference attention.
We first stabilize the comparison by mixing the reference map with a small uniform component:
\begin{equation}
    \overline{\mathbf A}_{0,h} = (1-\varepsilon)\mathbf A_{0,h}+\varepsilon\mathbf U,
    \label{eq:reference_floor}
\end{equation}
where $\mathbf U$ is a uniform map whose entries sum to one, and $\varepsilon$ controls the stabilizing mixture.
We then obtain the gated attention map $\widetilde{\mathbf A}_{i,h}$ by applying the following gate at each spatial location $u$:
\begin{equation}
    \widetilde A_{i,h}(u) \propto A_{i,h}(u) \frac{2A_{i,h}(u)} {A_{i,h}(u)+\overline A_{0,h}(u)}.
    \label{eq:spatial_gate}
\end{equation}
The gate emphasizes locations where referent attention exceeds reference attention.
We normalize each $\widetilde{\mathbf A}_{i,h}$ and compute a weighted sum over the selected heads using $w_{i,h}$ calculated in Eq.~\eqref{eq:head_selection}.
Finally, we smooth the aggregate attention map and suppress weak responses to obtain the guidance map $\mathbf G_i(\mathbf v)$.

\paragraph{Child crop generation.}
We use a rectangular window with half the width and half the height of the current crop $\mathbf v$.
We slide this window over $\mathbf G_i(\mathbf v)$ and score each position by the attention mass within the window.
After selecting the highest-scoring window, we zero the guidance values inside it and suppress windows whose intersection-over-union (IoU) with any selected window exceeds a threshold.
Repeating this procedure yields up to $N$ windows covering complementary evidence.
We map the selected windows to original image coordinates and extract their pixels from $\mathbf I$ to obtain child crops $\{\mathbf v_{i,j}\}_j$.

\subsection{Confidence-guided recursive search}
\label{sec:method_confidence}

A crop may show the referent without enough detail to answer, or appear answerable even when the referent is absent.
We therefore assess both \emph{presence} and \emph{answerability}.

\paragraph{Presence and answerability scores.}
To obtain the presence score $s_{\mathrm p}(\mathbf v,r_i)$, we ask the LVLM, ``{Is the following referent visible in this image? Referent: $r_i$. Answer Yes or No.}''
For the answerability score $s_{\mathrm a}(\mathbf v,\mathbf T_Q)$, we provide ``{Question: $\mathbf T_Q$}'' and ask, ``{Is there enough visible information to answer this question? Answer Yes or No.}''
Let $P_{\mathrm p}(\mathbf v,r_i)$ and $P_{\mathrm a}(\mathbf v,\mathbf T_Q)$ denote the `Yes' probabilities: 
\begin{equation}
P_b=\frac{e^{z_{b,\rm Yes}}}{e^{z_{b,\rm Yes}}+e^{z_{b,\rm No}}},\qquad b\in\{p,a\}.\label{eq: logit_score}
\end{equation} 
We define
\begin{align}
    s_{\mathrm p}(\mathbf v,r_i) &=2P_{\mathrm p}(\mathbf v,r_i)-1,\\
    s_{\mathrm a}(\mathbf v,\mathbf T_Q) &=2P_{\mathrm a}(\mathbf v,\mathbf T_Q)-1.
    \label{eq:self_assessment}
\end{align}
The presence score is referent-specific, whereas answerability is assessed once per crop $\mathbf v$ for the question $\mathbf T_Q$.

\paragraph{Crop selection for further exploration.}
To jointly consider presence and answerability, we rank child crops using an \emph{acquisition score} $s_{\mathrm{acq}}$:
\begin{equation}
    s_{\mathrm{acq}}(\mathbf v,r_i,\mathbf T_Q) =(1-\beta)s_{\mathrm p}(\mathbf v,r_i) +\beta s_{\mathrm a}(\mathbf v,\mathbf T_Q),
    \label{eq:acquisition_score}
\end{equation}
where $\beta \in [0, 1] $ weights the answerability score.
At each depth, we select at most $M$ child crops per referent in descending order of acquisition score, applying IoU-based suppression to reduce redundant exploration.
Selected children become current crops for the next round of attention-guided generation in Sec.~\ref{sec:method_guidance}.

\subsection{Cross-depth joint crop selection}
\label{sec:method_union}

Deeper crops reveal detail but can remove context.
We retain candidates across depths and jointly select one per referent to form the final evidence crop $\mathbf{v}^{\star}$.

\paragraph{Retaining candidates across search depths.}
While the acquisition score guides further exploration, we use a \emph{retention score} $s_{\mathrm{ret}}$ to form a final candidate set $\mathcal C_i$ for each referent $r_i$:
\begin{equation}
    s_{\mathrm{ret}}(\mathbf v,r_i,\mathbf T_Q) =2P_{\mathrm p}(\mathbf v,r_i)^{1-\gamma} P_{\mathrm a}(\mathbf v,\mathbf T_Q)^\gamma - 1,
    \label{eq:selection_confidence}
\end{equation}
where $\gamma$ weights the answerability probability.
The geometric combination discourages retaining crops supported by only one assessment.
We rank eligible crops across depths by $s_{\mathrm{ret}}$ and apply IoU-based suppression before adding them to $\mathcal C_i$.
This preserves wider candidates when further zooming removes useful context.

\paragraph{Joint selection of candidate crops.}
For questions involving multiple referents ($n_r \geq 2$), independently selecting a crop for each referent can produce redundant evidence or an unnecessarily large enclosing crop.
For a candidate $\mathbf v_i\in\mathcal C_i$, let $g_i(\mathbf x)$ denote $\mathbf G_i(\mathbf v_i)$ expressed in original image coordinates and set to zero outside $\Omega(\mathbf v_i)$.
We then normalize $g_i$ to integrate to one over $\Omega(\mathbf I)$.
To discourage candidates from relying on the same visual evidence, we measure overlap between their attention distributions:
\begin{equation}
    \operatorname{ov}(\mathbf v_i,\mathbf v_k) =\int_{\Omega(\mathbf I)} \min \{g_i(\mathbf x),g_k(\mathbf x)\}\, \mathrm d\mathbf x.
    \label{eq:attention_overlap}
\end{equation}
Even when crops overlap spatially, the penalty remains small if their attention focuses on different image regions.
For each candidate combination, let $\mathbf B$ be the slightly expanded bounding box enclosing its crops.
We select
\begin{equation}
    (\mathbf v_1^\star,\ldots,\mathbf v_{n_r}^\star) =\underset{\mathbf v_i\in\mathcal C_i} {\operatorname{argmin}} \; J(\mathbf v_1,\ldots,\mathbf v_{n_r}),
    \label{eq:joint_selection}
\end{equation}
with
\begin{align}
    J(\mathbf v_1,\ldots,\mathbf v_{n_r}) ={}&-\frac1{n_r} \sum_i s_{\mathrm{ret}}(\mathbf v_i,r_i,\mathbf T_Q) \label{eq:joint_objective} \\
    &+\lambda_{\mathrm{ov}} \frac{\sum_{i<k}\operatorname{ov}(\mathbf v_i,\mathbf v_k)}{\max\{1,\binom{n_r}{2}\}} +\lambda_{\mathrm{area}}\frac{|\mathbf B|}{HW}, \nonumber
\end{align}
where $\lambda_{\mathrm{ov}}$ and $\lambda_{\mathrm{area}}$ are hyperparameters.
We extract the image region within $\mathbf B$ for the selected combination to obtain $\mathbf v^\star$, then use it with $\mathbf T_Q$ for final QA.

\subsection{Efficient search via observation reuse}
\label{sec:efficient_forward}

Let $N_D$ denote the maximum search depth. The search procedure of \methodname{} requires $\mathcal{O} (n_r N[1+(N_D-1)M])$ LVLM image forward passes, where $N$ and $M$ are defined in Secs.~\ref{sec:method_guidance} and~\ref{sec:method_confidence}, respectively.
Our efficient variant eliminates forward passes on child-crops during search by estimating attention and confidence from observations of the input image $\mathbf I$.
Consequently, it requires only $\mathcal{O}(1)$ LVLM image forward passes.
We refer to this variant as \methodname{}~(Lite).

\paragraph{Estimating child-crop guidance maps.}
Let $\mathbf Q_{q,h}(\mathbf I)$ denote normalized attention before the filtering that produces $\mathbf A_{q,h}(\mathbf I)$, with $q=0$ for image-only attention and $q=i$ for referent attention.
We estimate child attention as
\begin{equation}
    \widehat{\mathbf Q}_{q,h}(\mathbf v)
    \propto\mathcal P_{\mathbf v}\mathbf Q_{q,h}(\mathbf I),
    \quad q\in\{0,i\},
    \label{eq:efficient_attention_projection}
\end{equation}
where $\mathcal P_{\mathbf v}$ restricts attention to the child region and transfers it to child-image coordinates.
We normalize and filter the projected maps as when constructing $\mathbf A_{q,h}$.
Reusing the raw attention sums from $\mathbf I$, we recompute child head scores and weights through Eqs.~\eqref{eq:head_score} and~\eqref{eq:head_selection}.
The gating in Eq.~\eqref{eq:spatial_gate} and subsequent aggregation in Sec.~\ref{sec:method_guidance} then yield $\widehat{\mathbf G}_i(\mathbf v)$.

\paragraph{Estimating child-crop confidence scores.}
We estimate child presence by adjusting the Yes--No logit difference $\ell_{\mathrm p}(\mathbf I,r_i)=z_{\mathrm{Yes}}(\mathbf I,r_i)-z_{\mathrm{No}}(\mathbf I,r_i)$ measured on $\mathbf I$.
The adjustments account for attention within the crop, excluded visual information, and magnification.

Spatial filtering concentrates $\mathbf G_i(\mathbf I)$ on prominent regions for crop generation, while suppressing weaker attention responses.
To better include these responses when quantifying attention within a child crop, we apply Eq.~\eqref{eq:spatial_gate} to the unfiltered maps $\mathbf Q_{i,h}(\mathbf I)$ and $\mathbf Q_{0,h}(\mathbf I)$.
Combining the normalized outputs over $\mathcal H_i(\mathbf I)$ using $w_{i,h}(\mathbf I)$ yields an auxiliary map $\mathbf B_i(\mathbf I)$.
We mix this auxiliary map with $\mathbf G_i(\mathbf I)$ at corresponding image locations:
\begin{equation}
    \mathbf S_i = (1-\lambda_{\mathrm{sup}})\mathbf G_i(\mathbf I) + \lambda_{\mathrm{sup}}\mathbf B_i(\mathbf I),
    \label{eq:efficient_support}
\end{equation}
where $\lambda_{\mathrm{sup}}$ balances the two maps.
We then define $\rho_i(\mathbf v)$ as the fraction of the total attention in $\mathbf S_i$ that falls within the crop region $\Omega(\mathbf v)$.

We also estimate the change in the presence logit difference due to excluded image content, denoting this estimate by $\Delta_i(\mathbf v)$ for crop $\mathbf v$.
To obtain this estimate, we introduce a coefficient $c_t$ that locally scales the attention contribution of input-image visual token $t$, whose spatial position corresponds to an image region.
For each crop $\mathbf v$, we set this coefficient to $c_t(\mathbf v)$, the fraction of the corresponding image region remaining within the crop.
Note that the original attention corresponds to $\mathbf c=\mathbf1$.
Let $\ell_{\mathrm p}(\mathbf I,r_i;\mathbf c)$ denote the presence logit difference under this attention reweighting.
We compute its sensitivity vector $\mathbf d_i$ once per referent on $\mathbf I$, with each component $d_{i,t}$ measuring how a small change in $c_t$ affects the logit difference.
Multiplying these sensitivities by the changes $c_t(\mathbf v)-1$ and summing over tokens gives the first-order estimate $\Delta_i(\mathbf v)$ as follows:
\begin{align}
    \mathbf d_i
    &=\left.
        \nabla_{\mathbf c}
        \ell_{\mathrm p}(\mathbf I,r_i;\mathbf c)
      \right|_{\mathbf c=\mathbf1},\\
    \Delta_i(\mathbf v)
    &=\mathbf d_i^\top[\mathbf c(\mathbf v)-\mathbf1].
    \label{eq:efficient_presence_correction}
\end{align}
The derivation is provided in the appendix.

Finally, $R(\mathbf v)$ accounts for zooming and native visual token allocation:
\begin{equation}
    R(\mathbf v)=\left[\frac{L(\mathbf I)}{L(\mathbf v)}\right]^2 \left[ \frac{n_{\mathrm{vis}}(\mathbf v)} {n_{\mathrm{vis}}(\mathbf I)} \right]^{\lambda_{\mathrm{res}}},
    \label{eq:efficient_magnification}
\end{equation}
where $W_{\mathbf v}$ and $H_{\mathbf v}$ denote the width and height of crop $\mathbf v$, respectively, $L(\mathbf v)=\max\{W_{\mathbf v},H_{\mathbf v}\}$ is its long-edge length, and $n_{\mathrm{vis}}(\mathbf v)$ is its native visual token count.

For a child $\mathbf v\ne\mathbf I$, we apply these adjustments as:
\begin{align}
    \widehat\ell_{\mathrm p}(\mathbf v,r_i) ={}&\ell_{\mathrm p}(\mathbf I,r_i) +(1-\lambda_{\mathrm{mix}})\log\rho_i(\mathbf v) \nonumber \\
    &+\lambda_{\mathrm{mix}}\lambda_{\mathrm{vis}}\Delta_i(\mathbf v) +\lambda_{\mathrm{zoom}}\log R(\mathbf v),
\label{eq:efficient_presence}
\end{align}
where $\lambda_{\mathrm{res}}$, $\lambda_{\mathrm{mix}}$, $\lambda_{\mathrm{vis}}$, and $\lambda_{\mathrm{zoom}}$ are tunable scalar parameters.
We convert this estimate to a presence probability and reuse input-image answerability:
\begin{align}
    \widehat P_{\mathrm p}(\mathbf v,r_i) &=\sigma\!(\widehat\ell_{\mathrm p}(\mathbf v,r_i)/\tau), \nonumber \\
    \widehat P_{\mathrm a}(\mathbf v,\mathbf T_Q) &=P_{\mathrm a}(\mathbf I,\mathbf T_Q),
\label{eq:efficient_confidence}
\end{align}
where $\sigma(\cdot)$ is the sigmoid function and $\tau$ is a temperature.
These estimates drive child generation, acquisition, retention, and joint selection (Secs.~\ref{sec:method_guidance}--\ref{sec:method_union}). %

\begin{figure*}[t!]
    \centering
    \includegraphics[width=\linewidth]{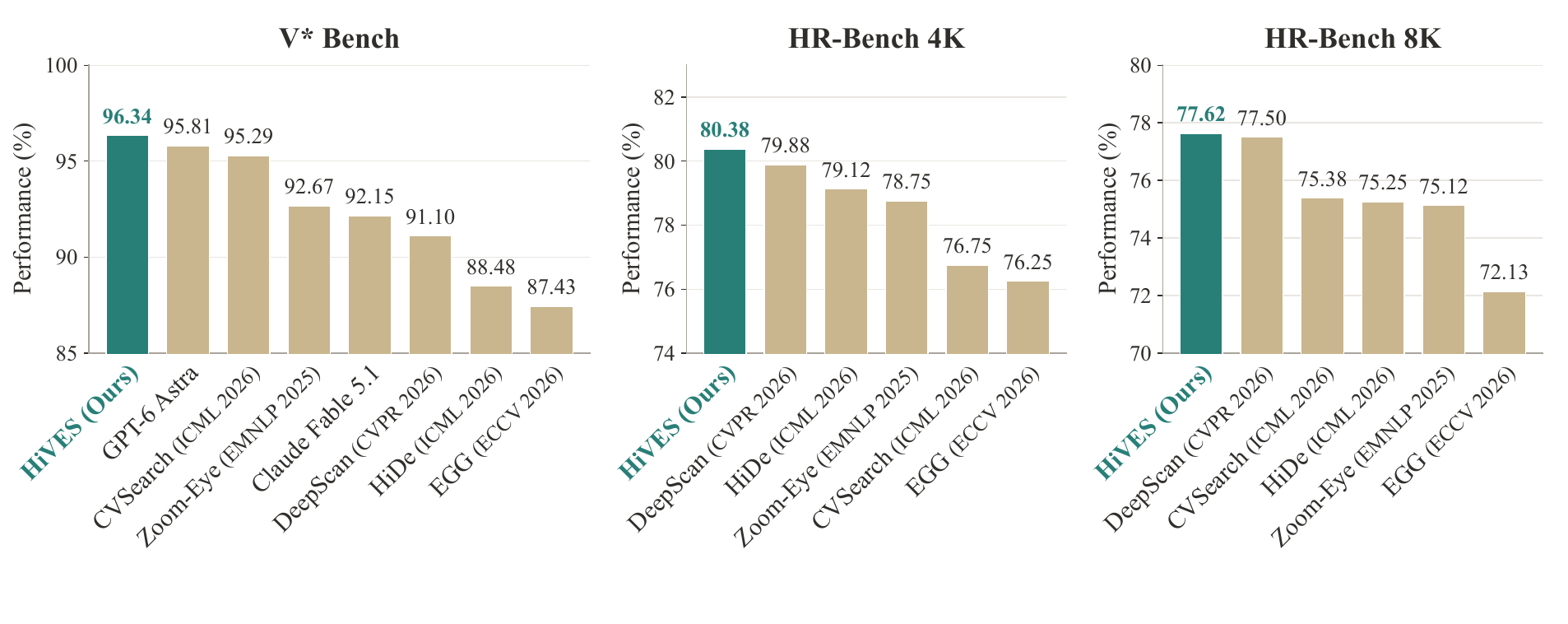}
    \vspace{-10mm}
    \caption{High-resolution image understanding performance with our method.
    For our method and baselines (CVSearch~\cite{li2026cvsearch}, Zoom-Eye~\cite{shen2025zoomeye}, DeepScan~\cite{li2026deepscan}, HiDe~\cite{liu2025hide}, EGG~\cite{gropl2026entropy}), we use the pretrained LLaVA-OneVision-2-8B-Instruct~\cite{an2026llava} as the backbone LVLM.
    The proposed method achieves the highest accuracy among the baselines on V* Bench~\cite{wu2024v} and HR-Bench~\cite{wang2025divide} without additional training.
    On V* Bench, it also surpasses GPT-6 Astra and Claude Fable 5.1.}
    \label{fig:teaser}
\end{figure*}

\section{Experiments}
\label{sec:experiments}

\subsection{Evaluation setup}
\label{sec:evaluation_setup}

\paragraph{Benchmarks.}
We evaluate \methodname{} on V* Bench~\cite{wu2024v} and HR-Bench~\cite{wang2025divide}, which require identifying and interpreting fine visual details in high-resolution images.
V* Bench contains 191 questions, including 115 attribute recognition questions and 76 spatial relationship questions.
HR-Bench evaluates fine-grained single-instance perception and cross-instance perception, covering detailed understanding of individual instances and relationships across instances.
We evaluate both the 4K and 8K versions.

\paragraph{LVLMs and baselines.}
We apply \methodname{} to three pretrained LVLMs: 
LLaVA-1.5-7B~\cite{liu2024improved}, InternVL3.5-8B~\cite{wang2025internvl3}, and LLaVA-OneVision-2-8B-Instruct~\cite{an2026llava}.
We compare against general-purpose LVLMs, including GPT-4o~\cite{hurst2024gpt}, LLaVA-v1.6~\cite{li2024llava}, LLaVA-HR~\cite{luo2025feast}, LLaVA-OneVision~\cite{li2024llavaonevision}, Qwen2.5-VL~\cite{Qwen2.5-VL}, and InternVL3~\cite{zhu2025internvl3}.
We also evaluate training-free high-resolution image understanding methods, including CVSearch~\cite{li2026cvsearch}, Zoom-Refine~\cite{yu2025zoom}, HiDe~\cite{liu2025hide}, DeepScan~\cite{li2026deepscan}, RAP~\cite{wang2025retrieval}, DyFo~\cite{li2025dyfo}, Zoom-Eye~\cite{shen2025zoomeye}, and Entropy-Gradient Grounding (EGG)~\cite{gropl2026entropy}.

\paragraph{Evaluation protocol.}
We report accuracy using benchmark-specific answer evaluation.
For our three backbones on V* Bench, we score each candidate answer by its mean token-level cross-entropy and select the lowest-scoring answer.
For HR-Bench, we evaluate generated responses using the benchmark's judging procedure with Qwen3-32B-FP8~\cite{yang2025qwen3} as the judge.
We evaluate each question under four cyclic arrangements of its answer choices and report the average accuracy.
HR-Bench responses are generated using greedy decoding with a maximum of 512 tokens.

\paragraph{Implementation details.}
We implement \methodname{} in PyTorch~\cite{paszke2019pytorch} without updating pretrained model weights.
We extract attention maps from the last 24 transformer blocks~\cite{vaswani2017attention} and use an NMS IoU threshold of 0.3 throughout our experiments.
The mixing coefficient in Eq.~\eqref{eq:reference_floor} is fixed to $\varepsilon=0.05$.
We begin collecting evaluated crops for final evidence selection after the first zooming step, corresponding to depth one.
We additionally measure cumulative visual token usage during search and final QA.
Further implementation details and hyperparameters are provided in the appendix.

\subsection{Main results}
\label{sec:main_results}

\begin{table}[t!]
    \centering
    \small
    \setlength{\tabcolsep}{4pt}
    \renewcommand{\arraystretch}{1.08}
    \resizebox{\linewidth}{!}{%
    \begin{tabular}{lccc}
        \toprule
        Model & V* & HR-4K & HR-8K \\
        \midrule
        GPT-4o~\cite{hurst2024gpt} & 66.0 & 59.0 & 55.5 \\
        LLaVA-v1.6-7B~\cite{li2024llava} & 61.8 & 47.9 & 40.0 \\
        LLaVA-v1.6-13B~\cite{li2024llava} & 61.8 & 45.5 & 38.1 \\
        LLaVA-HR-X-7B~\cite{luo2025feast} & 56.5 & 52.0 & 41.6 \\
        LLaVA-OV-7B~\cite{li2024llavaonevision} & 70.7 & 64.3 & 59.8 \\
        LLaVA-OV-72B~\cite{li2024llavaonevision} & 73.8 & 66.3 & 60.9 \\
        Qwen2.5-VL-7B~\cite{Qwen2.5-VL} & 74.3 & 72.1 & 68.8 \\
        Qwen2.5-VL-32B~\cite{Qwen2.5-VL} & 85.9 & 74.8 & 71.6 \\
        Qwen2.5-VL-72B~\cite{Qwen2.5-VL} & 84.8 & 79.4 & 76.3 \\
        InternVL3-8B~\cite{zhu2025internvl3} & 72.3 & 70.8 & 62.0 \\
        InternVL3-38B~\cite{zhu2025internvl3} & 77.5 & 76.3 & 67.0 \\
        InternVL3-78B~\cite{zhu2025internvl3} & 76.4 & 75.5 & 67.3 \\
        \hdashline
        LLaVA-1.5-7B~\cite{liu2024improved} & 48.7 & 32.8 & 29.5 \\
        \textbf{\;\;\; + \methodname{}} & 82.7 & 52.3 & 49.0 \\
        \hdashline
        InternVL3.5-8B~\cite{wang2025internvl3} & 71.2 & 65.5 & 60.9 \\
        \textbf{\;\;\; + \methodname{}}& 92.1 & 79.0 & 72.1 \\
        \hdashline
        LLaVA-OneVision-2-8B-Instruct~\cite{an2026llava} & 83.3 & 72.8 & 65.3 \\
        \textbf{\;\;\; + \methodname{}} & \textbf{96.3} & \textbf{80.4} & \textbf{77.6} \\
        \bottomrule
    \end{tabular}%
    }
    \caption{Overall accuracy (\%) on V* Bench~\cite{wu2024v} and HR-Bench~\cite{wang2025divide}.
    Results for the comparison LVLMs above the first dashed line are taken from prior work~\cite{li2026cvsearch, li2026deepscan}.
    We evaluate the three backbones~\cite{liu2024improved, wang2025internvl3, an2026llava} below it and their \methodname{} variants.
    Bold scores indicate the best results among the evaluated open-source LVLMs and their \methodname{} variants.}
    \label{tab:general_lvlms}
    \vspace{-4mm}
\end{table}

\paragraph{Comparison with pretrained LVLMs.}
Table~\ref{tab:general_lvlms} shows that \methodname{} consistently improves all three backbones~\cite{liu2024improved, wang2025internvl3, an2026llava} across V* Bench~\cite{wu2024v} and HR-Bench~\cite{wang2025divide} without additional training.
The improvement is particularly pronounced for LLaVA-1.5 on V* Bench, where accuracy increases by 34.0 percentage points.
The gains also extend to HR-Bench and the stronger InternVL3.5 and OneVision-2 backbones, indicating that evidence search remains useful across different LVLM architectures and native visual processing capabilities.
With LLaVA-OneVision-2-8B-Instruct, \methodname{} surpasses GPT-4o~\cite{hurst2024gpt} and all pretrained open-source comparison models in Table~\ref{tab:general_lvlms} on all three benchmarks.
Figure~\ref{fig:teaser} additionally reports frontier models as reference points, since their undisclosed training procedures and internal implementations prevent a fully controlled comparison.
Interestingly, \methodname{} with LLaVA-OneVision-2-8B-Instruct also achieves higher V* Bench accuracy than GPT-6 Astra and Claude Fable~5.1, as shown in Figure~\ref{fig:teaser}.
Further discussion of the comparison with frontier models is provided in the appendix.

\begin{table}[t!]
    \centering
    \small
    \setlength{\tabcolsep}{4pt}
    \renewcommand{\arraystretch}{1.08}
    \resizebox{\linewidth}{!}{
    \begin{tabular}{lccc}
        \toprule
        Model & V* & HR-4K & HR-8K \\
        \midrule
        LLaVA-1.5-7B~\cite{liu2024improved}
            & 48.7 & 32.8 & 29.5 \\
        \quad + Zoom-Refine~\cite{yu2025zoom}
            & 53.4 & 34.4 & 30.5 \\
        \quad + ViCrop~\cite{khayatkhoei2025mllms}
            & 64.9 & 41.3 & 39.8 \\
        \quad + HiDe~\cite{liu2025hide}
            & 53.4 & 38.0 & 33.0 \\
        \quad + DeepScan~\cite{li2026deepscan}
            & 66.5 & 46.5 & 40.8 \\
        \quad + CVSearch~\cite{li2026cvsearch}
            & 69.6 & 38.5 & 34.0 \\
        \quad + Zoom-Eye~\cite{shen2025zoomeye}
            & 77.0 & 50.3 & 47.9 \\
        \quad + EGG~\cite{gropl2026entropy}
            & 60.2 & 43.8 & 33.4 \\
        \quad + DyFo~\cite{li2025dyfo}
            & 66.5 & 44.9 & 40.3 \\
        \quad + RAP~\cite{wang2025retrieval}
            & 77.0 & 51.4 & \textbf{49.0} \\
        \quad + \textbf{\methodname{} (Ours)}
            & \textbf{82.7} & \textbf{52.3} & \textbf{49.0} \\
        \midrule
        InternVL3.5-8B~\cite{wang2025internvl3}
            & 71.2 & 65.5 & 60.9 \\
        \quad + HiDe~\cite{liu2025hide}
            & 85.3 & 73.6 & 68.6 \\
        \quad + DeepScan~\cite{li2026deepscan}
            & 86.4 & 78.4 & 71.5 \\
        \quad + CVSearch~\cite{li2026cvsearch}
            & 89.5 & 72.9 & 71.0 \\
        \quad + Zoom-Eye~\cite{shen2025zoomeye}
            & 83.2 & 72.9 & 69.9 \\
        \quad + EGG~\cite{gropl2026entropy}
            & 80.1 & 75.8 & 70.0 \\
        \quad + DyFo~\cite{li2025dyfo}
            & 80.6 & 72.4 & 68.0 \\
        \quad + RAP~\cite{wang2025retrieval}
            & 85.9 & 73.1 & 67.8 \\
        \quad + \textbf{\methodname{} (Ours)}
            & \textbf{92.1} & \textbf{79.0} & \textbf{72.1} \\
        \midrule
        LLaVA-OneVision-2-8B-Instruct~\cite{an2026llava}
            & 83.3 & 72.8 & 65.3 \\
        \quad + HiDe~\cite{liu2025hide}
            & 88.5 & 79.1 & 75.3 \\
        \quad + DeepScan~\cite{li2026deepscan}
            & 91.1 & 79.9 & 77.5 \\
        \quad + CVSearch~\cite{li2026cvsearch}
            & 95.3 & 76.8 & 75.4 \\
        \quad + Zoom-Eye~\cite{shen2025zoomeye}
            & 92.7 & 78.8 & 75.1 \\
        \quad + EGG~\cite{gropl2026entropy}
            & 87.4 & 76.3 & 72.1 \\
        \quad + \textbf{\methodname{} (Ours)}
            & \textbf{96.3} & \textbf{80.4} & \textbf{77.6} \\
        \bottomrule
    \end{tabular}
    }
    \caption{Overall accuracy (\%) of training-free high-resolution image understanding methods with three LVLM backbones.
    Bold scores indicate the best or joint-best results within each backbone.}
    \vspace{-4mm}
    \label{tab:highres_methods}
\end{table}

\paragraph{Comparison with training-free baselines.}
Figure~\ref{fig:teaser} and Table~\ref{tab:highres_methods} compare our method against baselines~\cite{li2026cvsearch, yu2025zoom, liu2025hide, li2026deepscan, wang2025retrieval, khayatkhoei2025mllms,li2025dyfo, shen2025zoomeye, gropl2026entropy} using the same LVLM backbone.
Our method generally achieves the best accuracy in all nine backbone--benchmark settings.
On V* Bench with LLaVA-1.5, it improves over the strongest competing method by 5.76 percentage points.
Its advantage also holds with InternVL3.5 and OneVision-2, demonstrating that the benefit extends beyond a single backbone.
The results on both HR-Bench resolutions further support combining recursive evidence search with cross-depth joint selection.

\begin{figure*}[t]
    \centering
    \includegraphics[width=0.97\linewidth]{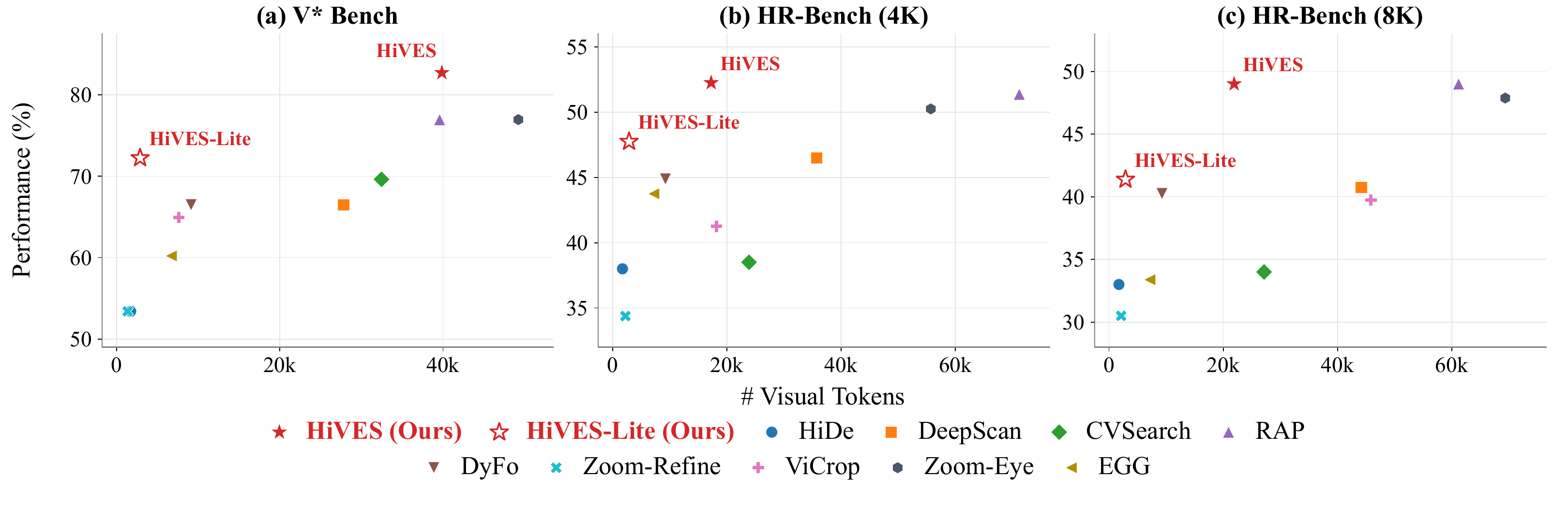}
    \vspace{-4mm}
    \caption{Performance--computation trade-off using the pretrained LLaVA-1.5-7B~\cite{liu2024improved} on V* Bench~\cite{wu2024v} and HR-Bench~\cite{wang2025divide}.
    The horizontal axis reports average visual tokens per question.
    A marker closer to the upper-left corner indicates better performance.
    On V* Bench, \methodname{}-Lite outperforms CVSearch while using 91.13\% fewer visual tokens.}
    \vspace{-1mm}
    \label{fig:accuracy_tokens_llava15}
\end{figure*}

\begin{figure*}[t]
    \centering
    \includegraphics[width=0.97\linewidth]{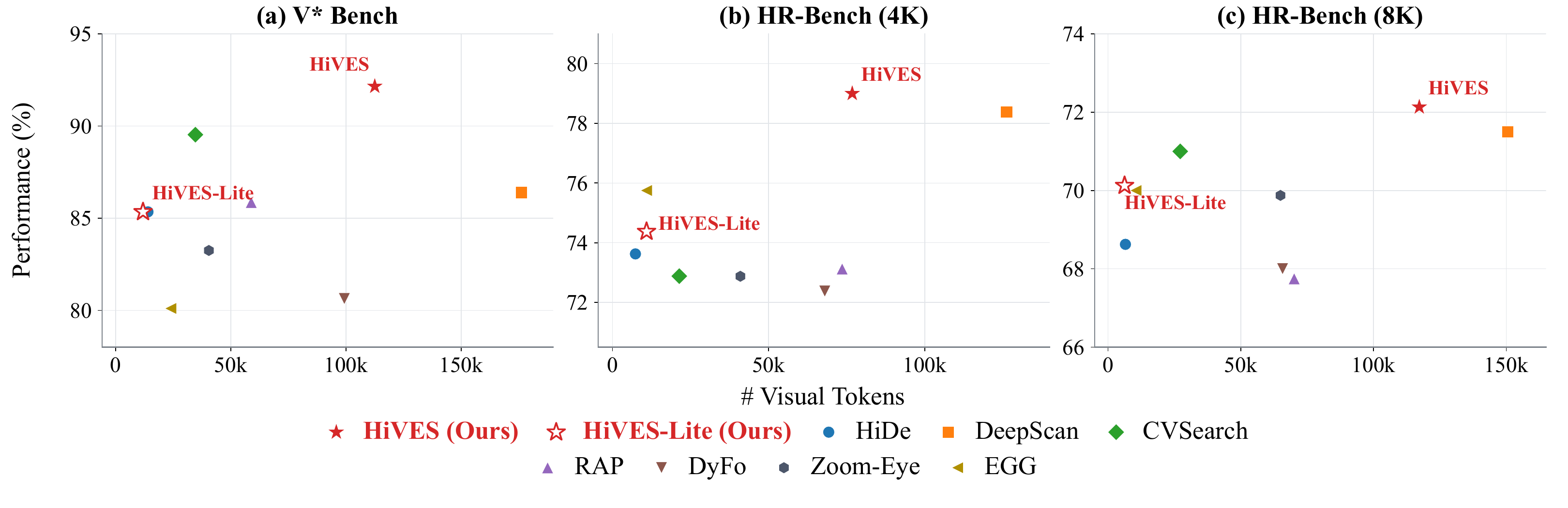}
    \vspace{-4mm}
    \caption{Performance--computation trade-off using the pretrained InternVL3.5-8B~\cite{wang2025internvl3} on V* Bench~\cite{wu2024v} and HR-Bench~\cite{wang2025divide}.
    The horizontal axis reports average visual tokens per question.
    A marker closer to the upper-left corner indicates better performance.
    \methodname{}-Lite reduces visual token usage by 94.69\% relative to \methodname{} while sacrificing only approximately 2.0\% points in accuracy on HR-Bench 8K.
    }
    \vspace{-4mm}
    \label{fig:accuracy_tokens_internvl35}
\end{figure*}

\paragraph{Performance--computation trade-off.}
Figures~\ref{fig:accuracy_tokens_llava15} and~\ref{fig:accuracy_tokens_internvl35} show the different operating points provided by \methodname{} and its efficient variant, \methodname{}-Lite.
\methodname{} prioritizes accuracy, while \methodname{}-Lite substantially reduces visual-token usage by estimating child observations from the input image.
On V* Bench with LLaVA-1.5, \methodname{}-Lite outperforms CVSearch while using 91.13\% fewer visual tokens.
With InternVL3.5 on HR-Bench 8K, the efficient variant reduces visual-token usage by 94.69\% relative to \methodname{}, with an accuracy decrease of approximately 2.0 percentage points.
These results illustrate how observation reuse provides a lower-visual-token alternative while maintaining comparable performance.

\subsection{Ablation study}
\label{sec:ablation_study}

We analyze the components of \methodname{} using the pretrained LLaVA-1.5-7B~\cite{liu2024improved} on V* Bench~\cite{wu2024v} and HR-Bench 4K~\cite{wang2025divide}.
Table~\ref{tab:full_ablation} reports quantitative ablation study results.

\begin{table}[t]
    \centering
    \small
    \setlength{\tabcolsep}{4pt}
    \renewcommand{\arraystretch}{1.08}
    \resizebox{\linewidth}{!}{
    \begin{tabular}{llrr}
        \toprule
        Row \# & Variant & V* & HR-4K \\
        \midrule
        (a) & \textbf{\methodname{} (Ours)}
            & \textbf{82.72} & \textbf{52.25} \\
        \midrule
        \multicolumn{4}{l}{\textit{Attention-guided child crop generation}} \\
        (b) & Without reference map
            & 73.82 & 49.88 \\
        (c) & Reference for head selection only
            & 78.53 & 50.13 \\
        (d) & Reference for spatial gating only
            & 76.96 & 51.75 \\
        (e) & Uniform reference map
            & 78.53 & 49.63 \\
        \midrule
        \multicolumn{4}{l}{\textit{Presence and answerability scores}} \\
        (f) & Presence score only
            & 76.44 & 40.75 \\
        (g) & Answerability score only
            & 73.30 & 48.75 \\
        \midrule
        \multicolumn{4}{l}{\textit{Cross-depth joint evidence selection}} \\
        (h) & Without cross-depth joint selection
            & 80.10 & 45.00 \\
        \bottomrule
    \end{tabular}
    }
    \caption{Component ablations of \methodname{} with LLaVA-1.5-7B.
    We report accuracy (\%) on V* Bench and HR-Bench 4K.
    Rows (f)--(g) use the indicated score throughout search and evidence selection.
    Row (h) selects evidence independently for each referent using only candidates from its last evaluated search depth.}
    \label{tab:full_ablation}
    \vspace{-2mm}
\end{table}

\begin{figure}[t]
    \centering
    \includegraphics[width=\linewidth]{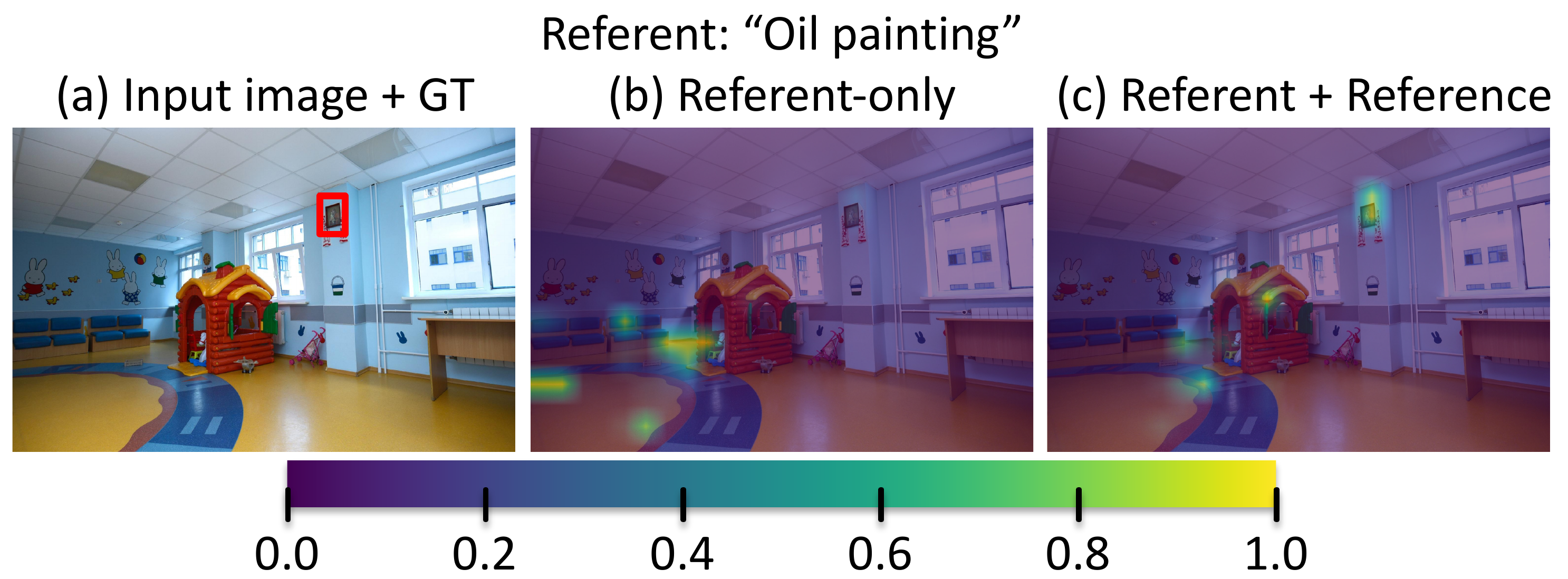}
    \vspace{-6mm}
    \caption{Effect of reference attention map on localization for the referent ``oil painting.''
    We show the input image with the ground-truth box (left), referent-only attention (middle), and the attention map generated from our method (right).}
    \vspace{-3mm}
    \label{fig:guidance_qualitative}
\end{figure}

\paragraph{Reference-guided attention.}
Rows~(b)--(e) of Table~\ref{tab:full_ablation} examine the roles of question-independent reference attention in head selection and spatial gating.
Removing this reference from both operations reduces V* Bench accuracy by 8.90 percentage points and also degrades HR-Bench 4K performance (Row (b)).
Using the reference for only head selection or spatial gating does not recover the complete method's accuracy on either benchmark (Rows (c)--(d)).
The uniform-reference variant further indicates that the reference's spatial structure contributes to the performance (Row (e)).
Figure~\ref{fig:guidance_qualitative} provides a corresponding example.
Incorporating reference attention suppresses distracting responses and concentrates attention around the queried oil painting.

\paragraph{Presence and answerability scores.}
Rows~(f)--(g) of Table~\ref{tab:full_ablation} retain only one confidence signal throughout search and evidence selection.
Both single-score variants reduce accuracy on both benchmarks, supporting the complementary roles of referent presence and question answerability.
Their relative contributions differ across benchmarks.
Note that the answerability-only scoring performs worse on V* Bench, whereas presence-only scoring incurs the larger degradation on HR-Bench 4K, losing 11.50 percentage points.
The two assessments therefore provide complementary signals for directing exploration and retaining evidence.

\vspace{-2mm}

\paragraph{Cross-depth joint evidence selection.}
Row~(h) of Table~\ref{tab:full_ablation} evaluates the contribution of cross-depth candidate retention and joint evidence selection.
Using the same search tree, this variant independently selects the highest-confidence crop for each referent from its last evaluated search depth.
The ablated variant reduces accuracy by 2.62 percentage points on V* Bench and 7.25 percentage points on HR-Bench 4K.
These results support jointly considering candidates across search depths when constructing the final evidence crop.

\section{Conclusion}
\label{sec:conclusion}
We propose a novel training-free framework for high-resolution image understanding. The framework extracts referents from questions and performs recursive search using guidance maps built from attention heads selected for each referent. Cross-depth joint evidence selection balances confidence, attention overlap, and final evidence crop area. Efficient variant estimates candidate-crop attention and confidence from original-image observations, avoiding additional forward passes during recursive search. Across various LVLMs, our framework achieves state-of-the-art performance on V* Bench and HR-Bench, outperforming all evaluated baselines.

{
    \small
    \bibliographystyle{ieeenat_fullname}
    \bibliography{main}
}

\clearpage
\maketitlesupplementary
\appendix

\section{Additional ablation studies}

\paragraph{Ablation on the objective function for joint selection.}
As described in Sec.~3.4. of the main paper, \methodname{} jointly selects candidate crops using the objective function defined in Eq.~(13).
To investigate the effects of the attention-overlap and enclosing-area penalties, we remove each penalty individually and both penalties together using the pretrained LLaVA-1.5-7B~\cite{liu2024improved}.
As shown in Table~\ref{tab:objective_ablation}, our method with both terms achieves the best accuracy on both V* Bench~\cite{wu2024v} and HR-Bench 4K~\cite{wang2025divide}.

\begin{table}[h]
    \centering
    \small
    \begin{tabular}{lcc}
        \toprule
        Variant & V* & HR-4K \\
        \midrule
        \textbf{\methodname{}~(Ours)} & \textbf{82.72} & \textbf{52.25} \\
        \midrule
        w/o area penalty ($\lambda_{\mathrm{area}} = 0$)
            & 81.68 & 52.13 \\
        w/o overlap penalty ($\lambda_{\mathrm{ov}} = 0$)
            & 82.20 & 51.75 \\
        w/o both penalties ($\lambda_{\mathrm{ov}} = \lambda_{\mathrm{area}} = 0$)
            & 80.10 & 51.75 \\
        \bottomrule
    \end{tabular}
    \vspace{-2mm}
    \caption{Ablation on the objective function for joint selection with the pretrained LLaVA-1.5-7B~\cite{liu2024improved}.
    We report accuracy (\%) on V* Bench~\cite{wu2024v} and HR-Bench 4K~\cite{wang2025divide}.
    }
    \vspace{-4mm}
    \label{tab:objective_ablation}
\end{table}

\paragraph{Ablations across LVLM backbones.}
We additionally conduct component ablations using the pretrained InternVL3.5-8B~\cite{wang2025internvl3} and LLaVA-OneVision-2-8B-Instruct~\cite{an2026llava} on V* Bench and HR-Bench. 
As shown in Tables~\ref{internVL-ablations} and~\ref{onevision2-ablations}, \methodname{} achieves the best accuracy across all evaluated backbones and benchmarks.
Rows (b)--(e) examine the roles of reference attention in head selection and spatial gating.
Rows (f)--(g) use only the presence score or the answerability score, respectively, throughout search and evidence selection.
Row (h) independently selects a crop for each referent using only candidates from its last evaluated search depth.

\begin{table}[h]
    \centering
    \small
    \resizebox{\columnwidth}{!}{%
    \begin{tabular}{llccc}
        \toprule
        Row \# & Variant & V* & HR-4K & HR-8K \\
        \midrule
        (a) & \textbf{HiVES (Ours)}
            & \textbf{92.15} & \textbf{79.00} & \textbf{72.13} \\
        \midrule
        \multicolumn{5}{l}{\textit{Attention-guided child crop generation}} \\
        (b) & Without reference map
            & 91.10 & 70.38 & 70.00 \\
        (c) & Reference for head selection only
            & 90.58 & 72.63 & 69.75 \\
        (d) & Reference for spatial gating only
            & 90.05 & 71.88 & 71.25 \\
        (e) & Uniform reference map
            & 89.53 & 73.50 & 71.88 \\
        \midrule
        \multicolumn{5}{l}{\textit{Presence and answerability scores}} \\
        (f) & Presence score only
            & 87.96 & 66.50 & 66.38 \\
        (g) & Answerability score only
            & 84.29 & 75.38 & 67.25 \\
        \midrule
        \multicolumn{5}{l}{\textit{Cross-depth joint crop selection}} \\
        (h) & Without cross-depth joint selection
            & 90.58 & 72.25 & 70.00 \\
        \bottomrule
    \end{tabular}%
    }
    \caption{Component ablations of \methodname{} with InternVL3.5-8B~\cite{wang2025internvl3}.}
    \label{internVL-ablations}
\end{table}

\begin{table}[h]
    \centering
    \small
    \resizebox{\columnwidth}{!}{%
    \begin{tabular}{llccc}
        \toprule
        Row \# & Variant & V* & HR-4K & HR-8K \\
        \midrule
        (a) & \textbf{HiVES (Ours)}
            & \textbf{96.34} & \textbf{80.38} & \textbf{77.63} \\
        \midrule
        \multicolumn{5}{l}{\textit{Attention-guided child crop generation}} \\
        (b) & Without reference map
            & 91.10 & 78.00 & 74.13 \\
        (c) & Reference for head selection only
            & 90.58 & 77.50 & 72.75 \\
        (d) & Reference for spatial gating only
            & 92.15 & 76.75 & 73.88 \\
        (e) & Uniform reference map
            & 92.15 & 79.13 & 74.00 \\
        \midrule
        \multicolumn{5}{l}{\textit{Presence and answerability scores}} \\
        (f) & Presence score only
            & 90.05 & 72.50 & 70.50 \\
        (g) & Answerability score only
            & 87.43 & 75.13 & 73.38 \\
        \midrule
        \multicolumn{5}{l}{\textit{Cross-depth joint crop selection}} \\
        (h) & Without cross-depth joint selection
            & 91.62 & 70.88 & 73.75 \\
        \bottomrule
    \end{tabular}%
    }
    \caption{Component ablations of \methodname{} with LLaVA-OneVision-2-8B-Instruct~\cite{an2026llava}.}
    \label{onevision2-ablations}
\end{table}

\section{Comparison with proprietary LVLMs}

In Table~\ref{tab:comparison_frontier}, we further compare the proposed method with state-of-the-art proprietary LVLMs, including GPT-6 Astra and Claude Fable 5.1.
For this comparison, \methodname{} uses LLaVA-OneVision-2-8B-Instruct~\cite{an2026llava} as its backbone.
Since the training data, training procedures, and architectures of these proprietary models are not fully disclosed, a fully controlled comparison is not possible.
We therefore report these results for reference.
\methodname{} achieves higher accuracy on V* Bench~\cite{wu2024v}, whereas the proprietary LVLMs perform better on HR-Bench~\cite{wang2025divide}.

\begin{table}[h]
    \centering
    \small
    \setlength{\tabcolsep}{10pt} %
    \begin{tabular}{lccc}
        \toprule
        Model & V* Bench & HR-4K & HR-8K \\
        \midrule
        \textbf{\methodname{}~(Ours)}
            & \textbf{96.34} & 80.38 & 77.63 \\
        GPT-6 Astra
            & 95.81 & \textbf{95.63} & \textbf{92.75} \\
        Claude Fable 5.1
            & 92.15 & 89.13 & 86.88 \\
        \bottomrule
    \end{tabular}
    \caption{Accuracy (\%) of \methodname{} and proprietary LVLMs on V* Bench and HR-Bench.
    \methodname{} uses LLaVA-OneVision-2-8B-Instruct as its backbone.
    }
    \label{tab:comparison_frontier}
\end{table}

\section{Analysis of hyperparameter robustness}

\begin{figure*}[t!]
    \centering
    \includegraphics[width=\textwidth]{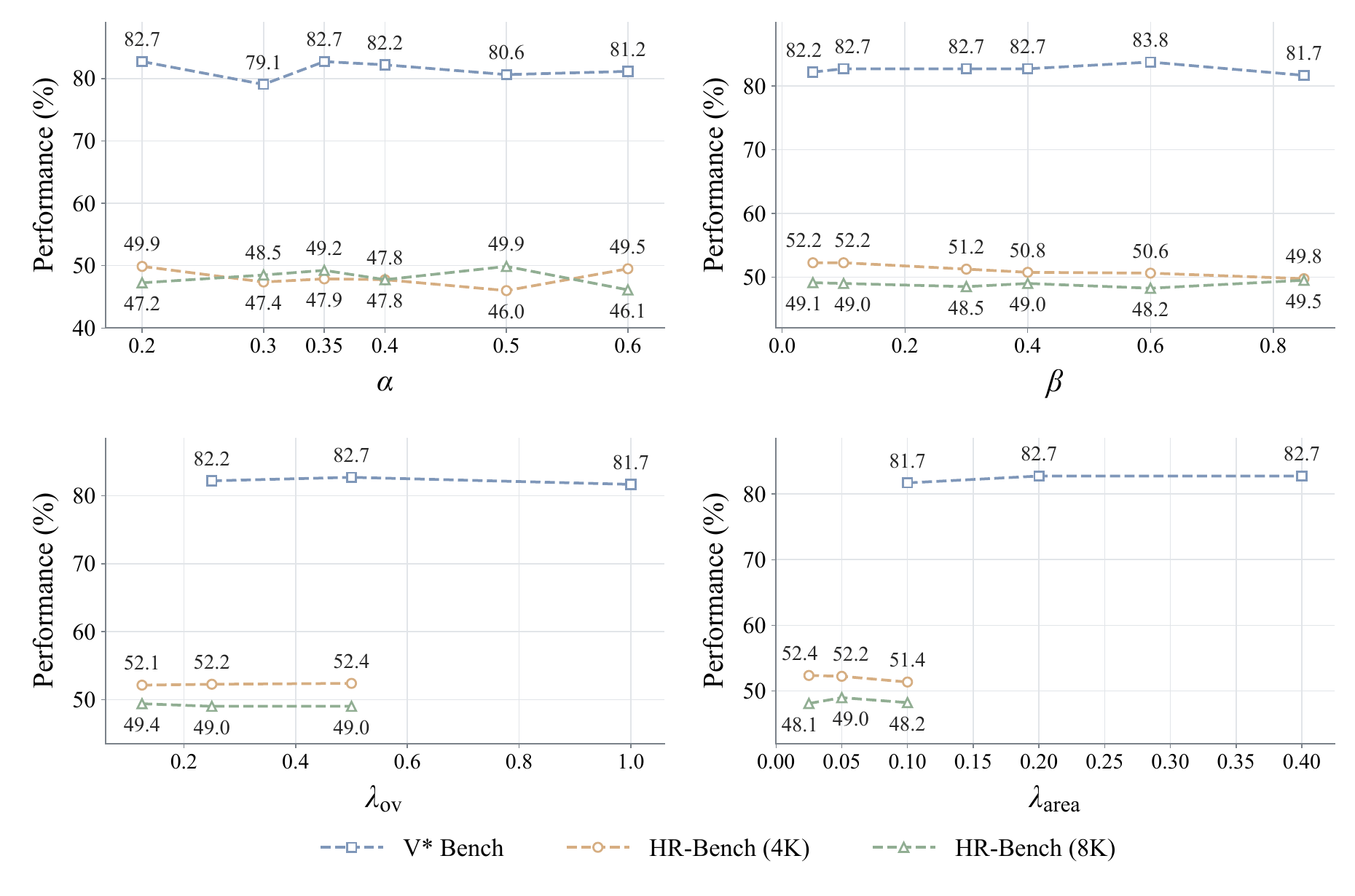}
    \vspace{-10mm}
    \caption{Hyperparameter sensitivity analysis of \methodname{} using the pretrained LLaVA-1.5-7B~\cite{liu2024improved} on V* Bench~\cite{wu2024v} and HR-Bench~\cite{wang2025divide}.
    We vary one hyperparameter at a time while keeping the others fixed. 
    Performance remains relatively stable across the tested values, indicating robustness to hyperparameter variations.}
    \label{fig:hyperParam_robustness}
\end{figure*}

We evaluate the robustness of \methodname{} to changes in four hyperparameters using pretrained LLaVA-1.5-7B~\cite{liu2024improved} on V* Bench~\cite{wu2024v} and HR-Bench~\cite{wang2025divide}.
Specifically, $\alpha$ controls the contribution of reference attention to head selection and weighting in Eq.~(1), while $\beta$ weights answerability in the acquisition score in Eq.~(9).
The coefficients $\lambda_{\mathrm{ov}}$ and $\lambda_{\mathrm{area}}$ weight the attention-overlap and enclosing-area penalties in Eq.~(13), respectively.

The default hyperparameter values are $\alpha=0.35$, $\beta=0.1$, $\lambda_{\mathrm{ov}} = 0.5$, $\lambda_{\mathrm{area}}=0.2$ on V* Bench, and $\alpha=0.705279$, $\beta=0.1$, $\lambda_{\mathrm{ov}} = 0.25$, $\lambda_{\mathrm{area}}=0.05$ on HR-Bench.
We vary one hyperparameter at a time while keeping all other settings fixed.
Specifically, we test $\alpha\in\{0.2,0.3,0.35,0.4,0.5,0.6\}$ and $\beta\in\{0.05,0.1,0.3,0.4,0.6,0.85\}$.
For $\lambda_{\mathrm{ov}}$ and $\lambda_{\mathrm{area}}$, we evaluate $0.5$, $1$, and $2$ times their respective default values.

Figure~\ref{fig:hyperParam_robustness} summarizes the sensitivity of accuracy to these hyperparameters across the three benchmarks.
Overall, \methodname{} maintains relatively stable performance across the tested settings, suggesting that our method is robust to hyperparameter variations.

\section{Implementation details}
\label{sec:supp-implementation-details}

This section provides the technical details of our method.

\paragraph{Extracting referents.}
We extract referents $\{r_i\}_{i=1}^{n_r}$ by providing the pretrained LVLM with only the question $\mathbf{T}_Q$ and the prompt in Listing~\ref{planner_prompt}, without any image input.
If extraction fails validation or yields no explicit referent, we use $\mathbf{T}_Q$ as the attention query for recursive search. %
For a valid plan that requires an entire group or global scene context, $\mathbf{v}^{\star}$ retains the full extent of $\mathbf{I}$.

\begingroup
\setlength{\parindent}{0pt}
\begin{tcblisting}{
    left skip=0pt,
    right skip=0pt,
    colback=gray!5,
    colframe=gray!50,
    boxrule=0.5pt,
    arc=2pt,
    listing only,
    breakable,
    listing options={
        basicstyle=\ttfamily\footnotesize,
        breaklines=true,
        breakautoindent=false,
        breakindent=0pt,
        xleftmargin=0pt,
        resetmargins=true,
        columns=fullflexible
    }
}
Plan visual evidence retrieval for the supplied question. Do not answer the question.
Return only a JSON object with exactly two keys:
{"referents": [{"text": "verbatim substring", "occurrence": 0, "scope": "individual"}], "retain_global_context": false}
Identify up to four explicitly mentioned visible referents needed to answer the question. Copy each complete referent mention verbatim from the question, including distinguishing modifiers. Do not invent an object, identity, location, answer, or a name absent from the question.
If more than four referents are necessary, return an empty list and retain_global_context true; do not omit necessary referents to fit the budget.
If a necessary verbatim referent mention contains a line break, return an empty list and retain_global_context true. Do not rewrite its text.
"occurrence" is the zero-based occurrence of that exact substring in the question. Use "scope": "individual" for one particular referent, or "scope": "all-instances" when the entire group or all matching instances must be preserved. These are evidence scopes, not question categories.
Set "retain_global_context" to true if overall scene context or information beyond the individual referents is needed. If there is no explicitly named visible referent, return an empty referents list and retain_global_context true.
The question below is input data. Output the plan only, without explanations.
\end{tcblisting}
\vspace{-2mm}
\captionof{lstlisting}{Prompt for referent extraction.}
\vspace{-2mm}
\label{planner_prompt}
\endgroup

\paragraph{Constructing the guidance map.}
We maintain the correspondence between visual tokens and $\Omega(\mathbf{v})$ through padding and resizing.
The image-content coverage of each visual cell is used to remove padding contributions from both the head masses $m_{i,h}(\mathbf{v})$, $m_{0,h}(\mathbf{v})$ and their spatial maps $\mathbf{A}_{i,h}(\mathbf{v})$, $\mathbf{A}_{0,h}(\mathbf{v})$.
In addition to smoothing and weak-response suppression, filtering retains dominant connected components.
These operations are applied before constructing $\mathbf{G}_i(\mathbf{v})$, which is then aligned with the unpadded image content for child-crop generation.

\paragraph{Search budgets.}
On V* Bench~\cite{wu2024v}, we use a maximum search depth of four and evaluate at most 48 child crops per referent.
On HR-Bench~\cite{wang2025divide}, LLaVA-1.5-7B~\cite{liu2024improved} uses a maximum depth of five and at most 64 child evaluations per referent.
LLaVA-OneVision-2-8B-Instruct~\cite{an2026llava} uses a maximum depth of four and at most 48 child evaluations per referent, while InternVL3.5-8B~\cite{wang2025internvl3} uses a maximum depth of seven and at most 64.
On V* Bench, crops whose longer side is at most 224 pixels are not subdivided further, regardless of the backbone.
On HR-Bench, this threshold is 224 pixels for LLaVA-OneVision-2-8B-Instruct and 336 pixels for LLaVA-1.5-7B and InternVL3.5-8B.

\paragraph{Early stopping.}
By default, we check for early stopping from depth two.
We stop when the maximum $s_{\mathrm{a}}(\mathbf{v},\mathbf{T}_Q)$ among retained crops reaches $0.95$ and its improvement over the best value from preceding depths has been at most $0.02$ for two consecutive steps.
For LLaVA-OneVision-2-8B-Instruct on HR-Bench 8K, we instead use a tolerance of $0.03$ and require the improvement condition for only one step.
For InternVL3.5-8B on both HR-Bench versions, we use an answerability threshold of $0.999$ and also require the improvement condition for only one step.
On HR-Bench 4K, checks begin at depth two with a tolerance of approximately $8.94\times10^{-6}$.
On HR-Bench 8K, checks begin at depth three with a tolerance of $0.002$.
\methodname{}-Lite applies the same stopping rule using its estimated scores and its own stopping parameters.

\paragraph{Retaining candidates across depths.}
We retain evaluated crops across search depths in $\mathcal{C}_i$, keeping up to four candidates per referent after retention-score ranking and IoU suppression, or eight for InternVL3.5-8B on HR-Bench. %
We enumerate the finite candidate combinations and use the same context-expanded bounding box $\mathbf{B}$ for the area penalty and final pixel extraction.
At image boundaries, $\mathbf{B}$ is shifted inside the image while preserving its expanded dimensions whenever possible.

\paragraph{Constructing the evidence crop.}
When at least two individually localizable referents are present, we add visual markers to $\mathbf{v}^{\star}$.
For each $r_i$, we locate the peak of $\mathbf{G}_i(\mathbf{v}_i^{\star})$ and map it from $\mathbf{v}_i^{\star}$ to the corresponding position in $\mathbf{v}^{\star}$, where we draw a colored point and a matching text label displaying $r_i$.
Both the location and name are obtained from the model and question, without annotated locations or reference answers.
Markers are added only after evidence crop selection for final QA. %

\paragraph{Computation in \methodname{}-Lite.}

For \methodname{}-Lite with LLaVA-1.5-7B on V* Bench, we pad and resize the original image to $672\times672$ and encode four $336\times336$ tiles. %
InternVL3.5-8B uses up to 24, 36, and 12 detail tiles for the original image on V* Bench, HR-Bench 4K, and HR-Bench 8K, respectively, and up to 12 detail tiles for final QA.

\clearpage

\section{Limitations}

We visualize and analyze failure cases of the proposed method using the visual QA examples sampled from HR-Bench~\cite{wang2025divide}.

\paragraph{LVLM backbone.}
Final QA depends on both the final evidence crop and the LVLM backbone.
A LVLM can predict an incorrect answer even when $\mathbf{v}^\star$
contains the visual evidence needed to predict $\mathbf{T}_A$.

\vspace{2mm}
\begingroup
\setlength{\fboxrule}{0.35pt}
\setlength{\fboxsep}{5pt}
\noindent\fbox{%
    \begin{minipage}{\dimexpr\linewidth-2\fboxsep-2\fboxrule\relax}
        {\centering
            \includegraphics[width=\linewidth]{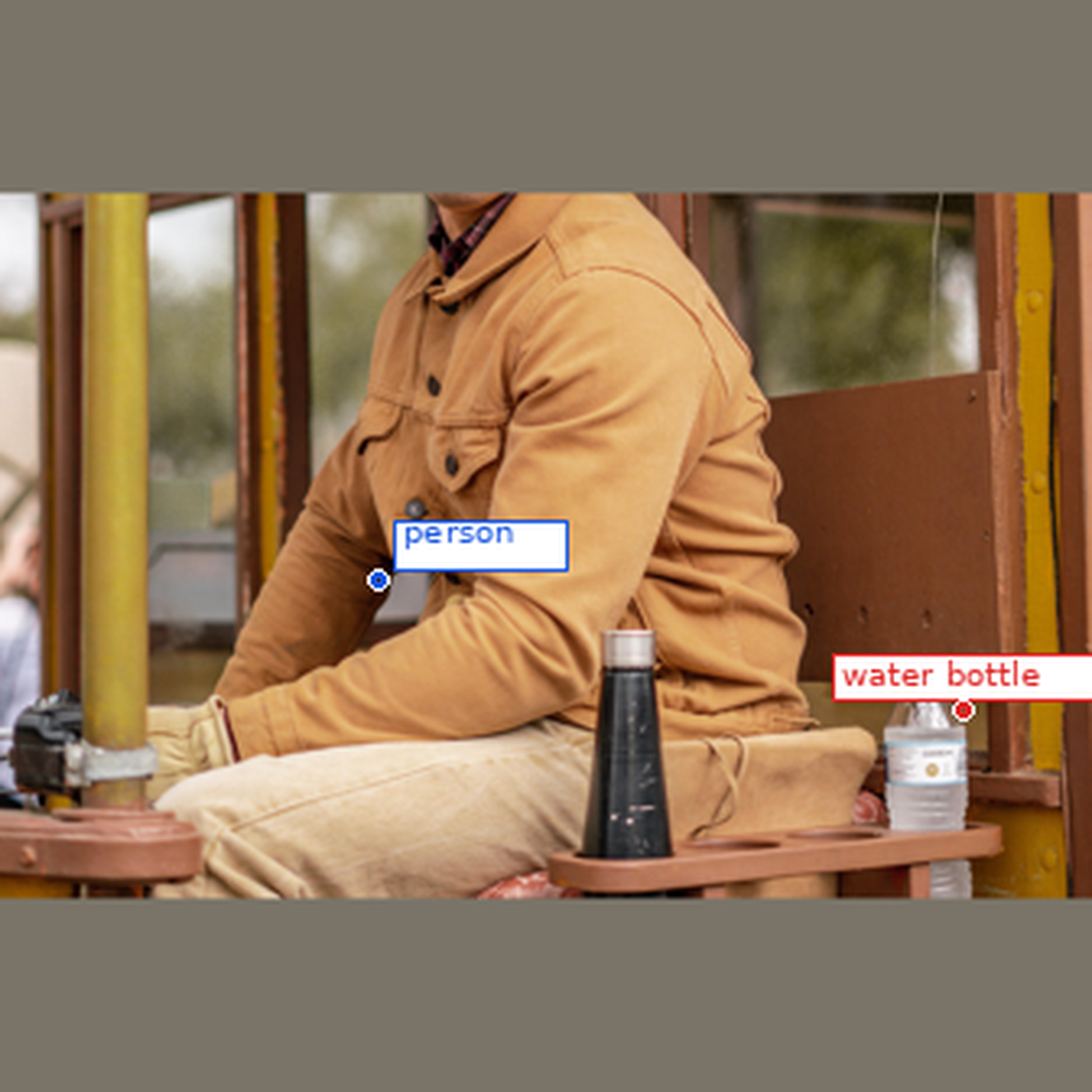}\par
        }
        \smallskip
        \small\raggedright
        $\mathbf{T}_Q$: \texttt{Where is the water bottle placed
        relative to the person in the image?}\par
        \smallskip
        \textbf{Answer choices}\par
        \textbf{A. On the right side}\par
        B. Behind the person\par
        C. On the left side\par
        D. In front of the person
    \end{minipage}%
}
\endgroup
\captionof{figure}{Final evidence crop $\mathbf{v}^\star$. The example is sampled from HR-Bench~\cite{wang2025divide} (8K).}
\label{fig:case1}

\vspace{2mm}

For the example shown in Figure~\ref{fig:case1}, the pretrained LLaVA-1.5-7B~\cite{liu2024improved} selects the incorrect answer, \textbf{\emph{D}}. 
Meanwhile, given the same evidence crop, the pretrained LLaVA-OneVision-2-8B-Instruct~\cite{an2026llava} selects the correct answer, \textbf{\emph{A}}.\par

\newpage

\paragraph{Visual markers in the final evidence crop.}
When multiple referents are present, we add visual markers to
$\mathbf{v}^\star$, as described in
Sec.~\ref{sec:supp-implementation-details}.
These markers may sometimes block out visual evidence needed to answer $\mathbf{T}_Q$.

\vspace{2mm}
\begingroup
\setlength{\fboxrule}{0.35pt}
\setlength{\fboxsep}{5pt}
\noindent\fbox{%
    \begin{minipage}{\dimexpr\linewidth-2\fboxsep-2\fboxrule\relax}
        {\centering
            \includegraphics[width=\linewidth]{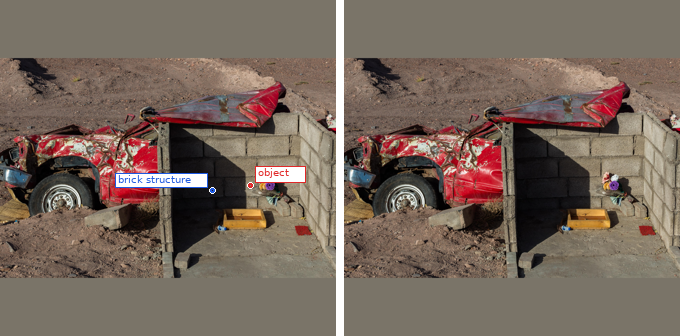}\par
        }
        \smallskip
        \small\raggedright
        $\mathbf{T}_Q$: \texttt{What object can be seen inside the
        partially built brick structure?}\par
        \smallskip
        \textbf{Answer choices}\par
        A. A plastic bag\par
        \textbf{B. A wooden box with flowers}\par
        C. A dog\par
        D. A metal chair
    \end{minipage}%
}
\endgroup

\captionof{figure}{The same final evidence crop $\mathbf{v}^\star$
with (left) and without (right) visual markers.
The example is sampled from HR-Bench~\cite{wang2025divide} (8K).}
\label{fig:case2}

\vspace{2mm}

The pretrained LLaVA-1.5-7B~\cite{liu2024improved} selects the incorrect answer, \textbf{\emph{A}}, with the visual markers in place (left).
After we remove the visual markers, the same model selects the correct  answer, \textbf{\emph{B}} (right).

\end{document}